\documentclass[letterpaper, 10 pt, conference]{ieeeconf}  

\IEEEoverridecommandlockouts                              

\usepackage{graphicx}
\usepackage{booktabs}
\usepackage{amsmath}
\usepackage{amssymb}
\usepackage{todonotes}
\usepackage{float}
\usepackage{dblfloatfix}
\usepackage{url}

\title{\LARGE \bf
Train Harder, Transfer Easier: Hidden Force-Regime Coverage in Contact-Rich Bimanual Extraction
}

\author{Hanyang Zhong, Liman Wang, Yaochu Jin,
Andy Tyrrell, Tomohiro Shibata, and Jihong Zhu$^{*}$%
\thanks{Hanyang Zhong, Liman Wang, Andy Tyrrell,
and Jihong Zhu are with the School of Physics, Engineering
and Technology, University of York, York YO10 5DD, U.K.
(e-mail: hanyang.zhong@outlook.com, jihong.zhu@york.ac.uk).}%
\thanks{Yaochu Jin is with the School of Engineering,
Westlake University, Hangzhou 310030, China.}%
\thanks{Tomohiro Shibata is with the Graduate School of Life
Science and Systems Engineering, Kyushu Institute of Technology,
Kitakyushu 808-0196, Japan.}%
\thanks{$^{*}$Corresponding author: Jihong Zhu.}%
}

\begin{document}

\maketitle
\thispagestyle{empty}
\pagestyle{empty}

\begin{abstract}
Robot learning datasets are often curated for visual and semantic diversity, but contact-rich manipulation can also depend on coverage over physical regimes that are not visually indicated by object appearance.
We study this issue through bimanual stopper removal using a programmable bottle-like platform that varies nominal motor-referenced pulling resistance while preserving external appearance and task geometry.
Using ACT, training on higher resistance regimes transfers reliably to lower regimes, including the no-added-resistance baseline, whereas upward transfer is substantially weaker.
Trajectory-extension controls show that deliberately extending lower-regime post-grasp motion improves some upward transfer but does not reproduce high-resistance training; the transfer ordering tracks sustained loading exposure rather than trajectory length.
Fixed-budget mixtures further show that limited high-resistance data
can expand the reliable operating range, while real-bottle
pressure-condition experiments reproduce the harder-to-easier trend outside the programmable device.
Website: \url{force-regime.github.io/Force-Regime}
\end{abstract}

\section{INTRODUCTION}

Contact-rich manipulation requires motion--force coordination under contact conditions often hidden from vision~\cite{suomalainen2022survey,tsuji2026contactrichsurvey,liu2025forcemimic,chen2025dexforce,reassemble2025}.
While robot learning datasets increasingly cover visual, task, and object diversity~\cite{walke2023bridgedata,khazatsky2024droid,openx2023}, they may still underrepresent force interactions needed for contact-rich generalization.
We study this missing coverage axis by varying physical regimes that are ``hidden'' in the sense made precise in Sec.~\ref{sec:learning_protocol}: not visually indicated, not given to the policy as a label, but partially observable through contact.
ACT~\cite{zhao2023aloha} achieves strong real-robot performance, but its generalization under fixed appearance and changing contact resistance remains unclear; isolating this question requires repeatable physical variation because contact forces and force sensing remain difficult to simulate accurately~\cite{wang2022tacto,si2022taxim,dufrene2024grasp}.

\begin{figure*}[t]
    \centering
    \includegraphics[width=\linewidth]{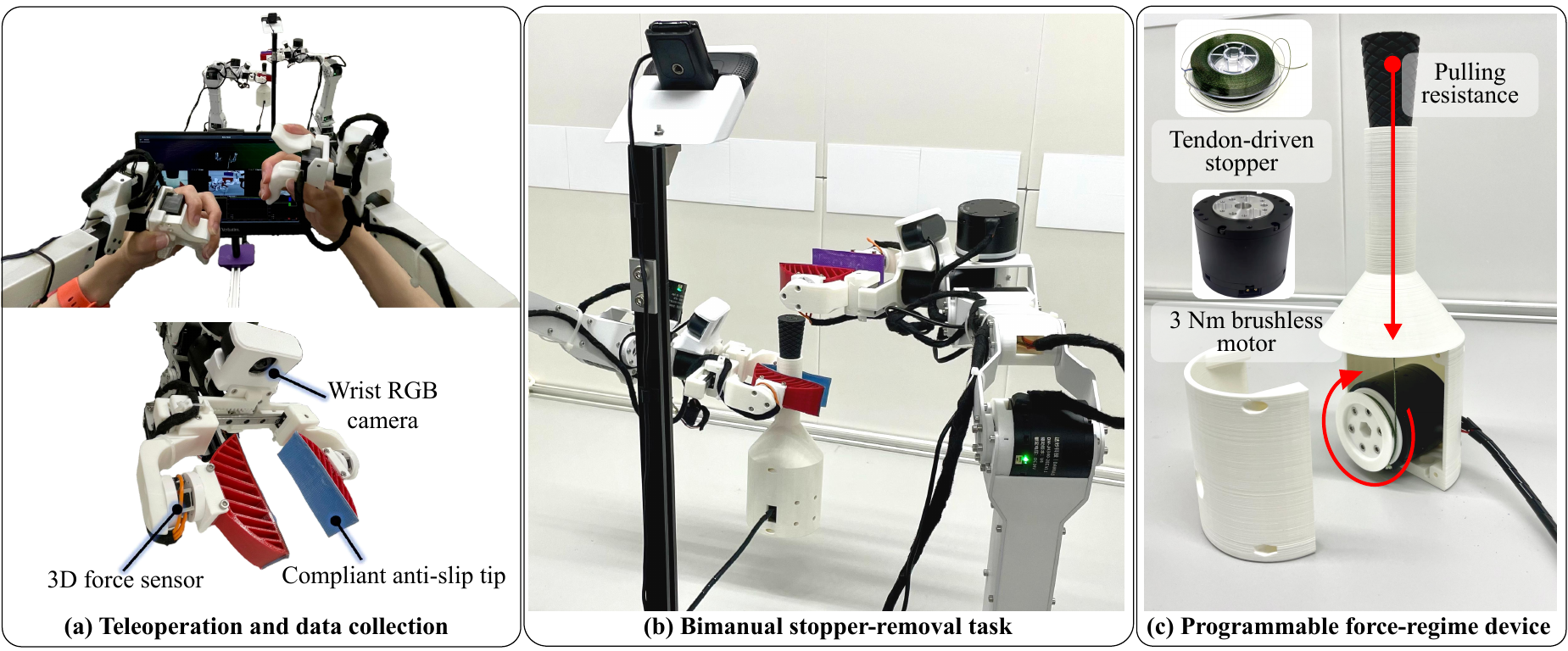}
    \caption{
    System overview. 
    (a) Teleoperation and multimodal sensing with wrist RGB cameras, gripper-mounted 3D force sensors, and compliant anti-slip fingertips. 
    (b) Contact-rich bimanual stopper removal, where one arm stabilizes the bottle-like body and the other removes the stopper. 
    (c) Programmable force-regime device: a tendon-driven stopper and motorized spool generate repeatable hidden pulling resistance while preserving the external task geometry.
    }
    \label{fig:system}
\end{figure*}

We address this gap with bimanual stopper removal as a controlled physical probe, using a programmable bottle-like platform (Fig.~\ref{fig:system}(c)) that varies hidden, motor-referenced pulling resistance while preserving external task geometry.
Using ACT, we find a pronounced asymmetric force-regime generalization under this controlled variation: policies trained in higher motor-resistance regimes transfer reliably to lower regimes, whereas upward transfer is substantially weaker.
We call this pattern \emph{downward compatibility}: harder-regime demonstrations contain post-grasp behaviors, with sustained loaded pulling and task-appropriate release timing, that remain successful under easier regimes.
A trajectory-extension control probes this behavioral-coverage interpretation. Deliberately extending post-grasp motion in lower-regime demonstrations improves some upward transfer, but even the longest and farthest 12~N-ext demonstrations reach only 37\% at 18~N versus 97\% for true 18~N training; across demonstration sets, transfer tracks time under load and force impulse rather than duration or displacement.
Fixed-budget mixtures further show that a few high-resistance demonstrations improve hard-regime reliability while preserving easier-regime performance in the tested mixtures, and real-bottle atmospheric-pressure/negative-pressure (AP/NP) evidence reproduces an analogous harder-to-easier trend outside the programmable device.

Our contributions are:
(i) a directional hidden force-regime coverage gap in contact-rich bimanual extraction, robust across random seeds, action-chunk lengths, and demonstration subsets;
(ii) trajectory-extension controls showing that trajectory length alone does not explain the asymmetry, and a fixed-budget study showing that a handful of high-resistance demonstrations expands the reliable operating range; and
(iii) a programmable stopper-removal platform that isolates visually hidden pulling resistance, with repeatability verification and real-bottle AP/NP evidence.
We will release the hardware, code, datasets, and models.

\section{Related Work}

\paragraph{Bimanual visuomotor imitation}
ALOHA and ACT learn fine-grained bimanual skills from teleoperated demonstrations~\cite{zhao2023aloha,fu2024mobilealoha}, while UMI reduces the cost of collecting diverse demonstrations~\cite{chi2024umi}, and recent work further captures inter-arm dependencies for bimanual manipulation~\cite{lee2025interact}. These methods show strong performance, but their generalization under fixed appearance and changing hidden contact resistance remains less understood.

\paragraph{Force-aware contact-rich learning}
Contact-rich manipulation depends on interaction forces, compliance, slip, and release events that are only partially observable from vision~\cite{suomalainen2022survey,lee2020visiontouch,calandra2018morefeeling,guzey2023tdex}. Recent work incorporates force or tactile signals into imitation learning and demonstration collection~\cite{liu2025forcemimic,chen2025dexforce,ablett2025forcematched,yu2025mimictouch}, while related methods study force-aware curricula and visuo-tactile or hybrid force-position control~\cite{liu2025factr,huang2025vitac,fang2026forcepolicy}. Rather than modifying the learning procedure to handle force, we study cross-regime generalization when appearance and task geometry are fixed.

\paragraph{Controlled physical variation for robot learning}

Simulation and domain randomization scale visual and geometric variation~\cite{tobin2017domain,peng2018dynamics}, but contact-rich force interactions and sensing remain difficult to model accurately~\cite{wang2022tacto,si2022taxim}.
Our repeatable real-world apparatus instead programs object-side pulling resistance with fixed visible geometry, complementing reset and robot-side impedance/stiffness methods~\cite{dufrene2024grasp,kim2022scape,abudakka2020variable} for controlled train--test transfer and fixed-budget coverage studies.


\section{System and Task}
\label{sec:system_task}

\paragraph{Robot platform}
We study bimanual stopper removal on a TRLC DK1 dual-arm platform~\cite{trlc_dk1}, shown in Fig.~\ref{fig:system}(a): two 6-DoF arms, each with a two-finger gripper carrying two in-house fingertip 3D force sensors.
Each sensor combines three single-axis load cells in a rigid triangular arrangement, and every axis is calibrated against externally applied reference forces with a sensor-specific affine fit; across the 12 calibrated axes the fits achieve $R^2=0.9865$--$0.9995$ with residual RMSE of 0.14--0.70~N.
Observations comprise three RGB streams at $640\times480$ (two wrist-mounted, one global), both-arm joint and gripper positions, robot-reported joint and gripper torques, and the four calibrated fingertip 3D force readings, all synchronized at 20~Hz.
Demonstrations are collected through joint-mapping teleoperation.

\paragraph{Programmable stopper device}
Motivated by the need for repeatable real-world force variation, we design a programmable bottle-like device for bimanual stopper removal (Fig.~\ref{fig:system}(c)), consisting of a bottle-like exterior and a hidden motor-driven tendon-and-spool mechanism that applies programmable resistance along the removal direction without changing the visible geometry. The tendon winds around a 22.5~mm-radius motor-driven spool; a 200~Hz controller converts the desired motor-referenced resistance into spool torque while enforcing travel, velocity, and torque limits.

\begin{figure*}[t]
    \centering
    \includegraphics[width=\linewidth]{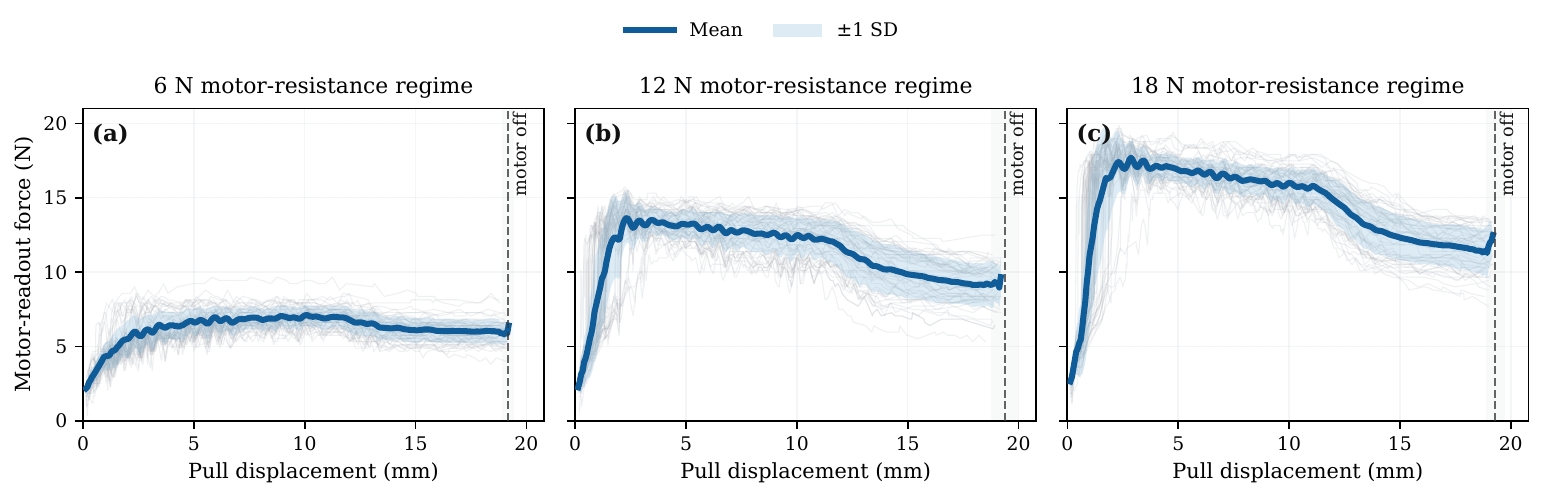}
\caption{
Motor-referenced force--displacement profiles over 50 manual pull trials per nonzero regime.
The plotted force is the device's internal motor-side resistance readout, converted to tendon force and zeroed at the motor-off baseline; passive external removal forces are not included.
Panels show the nonzero commanded regimes: 6, 12, and 18~N.
Light traces show individual trials, blue curves denote means, and shaded bands denote $\pm 1$ SD.
Dashed lines mark motor-off after stopper release.
}
    \label{fig:force_profiles}
\end{figure*}

Regimes are visually hidden and repeatable, and the device resets manually in under 10~s between trials, so policies must handle physical variation rather than read it off visual cues.

We use four nominal motor-referenced resistance regimes: 0, 6, 12, and 18~N. These labels denote the motor-side readout of the internal controller, converted to tendon force using the spool radius and zeroed at the motor-off condition; they are device-reported added resistance, not constant external stopper-removal forces, and vary with pull displacement according to the programmed profile (Fig.~\ref{fig:force_profiles}). The 0 N regime is a no-added-motor-resistance baseline: passive friction, damping, stopper weight, and structural drag remain, and handheld force-gauge measurements indicate an unavoidable external removal baseline of approximately 2--3 N. The device therefore varies hidden physical difficulty while holding appearance, pose, and task geometry fixed.

Figure~\ref{fig:force_profiles} verifies that the nonzero regimes produce separated and repeatable force--displacement profiles over 50 manual pull trials per regime, with consistent release positions and motor-off behavior after release. 
This reduces uncontrolled object variation as an explanation for systematic train--test differences across force regimes.
A 1000-cycle test at 20~N, above the maximum experimental regime, produced no structural damage, tendon breakage, or spool slippage, and post-test manual pulls stayed within $\pm1$~N of target.

\begin{table}[t]
\centering
\scriptsize
\setlength{\tabcolsep}{4pt}
\renewcommand{\arraystretch}{0.96}
\caption{Key programmable stopper-device parameters.}
\label{tab:device_params_main}
\begin{tabular}{lc}
\toprule
\textbf{Parameter} & \textbf{Value} \\
\midrule
Body / tendon & PLA / UHMWPE fiber \\
Nominal resistance regimes & 0, 6, 12, 18~N \\
Motor / control mode & DM4310 (3~Nm rated) / MIT torque \\
Controller frequency & 200~Hz \\
Spool radius & 22.5~mm \\
Max. commanded torque & 0.80~Nm \\
Max. travel / velocity & 40~mm / 0.12~m/s \\
Pullout displacement & 20~mm \\
Robustness test & 1000 cycles at 20~N \\
\bottomrule
\end{tabular}
\end{table}

\paragraph{Task}
We use bimanual stopper removal as a compact contact-rich extraction task. From a fixed workspace pose (Fig.~\ref{fig:system}(b)), one arm stabilizes the bottle-like device while the other grasps the stopper, pulls against hidden resistance, handles sudden release, and completes a lift-and-place motion. The lift-and-place completion makes success unambiguous, and we standardize pull direction, lift height, side-display pose, and placement location across force regimes. Train--test differences are therefore not driven by visible task geometry or goal specification. Instead, hidden resistance changes the contact behavior required for success, including contact duration, release timing, and post-grasp pulling progression~\cite{suomalainen2022survey}.

\section{Learning Setup and Experimental Protocol}
\label{sec:learning_protocol}

\begin{table}[t]
\centering
\scriptsize
\setlength{\tabcolsep}{4.0pt}
\renewcommand{\arraystretch}{0.94}
\caption{Main ACT training and inference settings.}
\label{tab:policy_hyperparameters_main}
\begin{tabular}{lc}
\toprule
\textbf{Parameter} & \textbf{ACT} \\
\midrule
RGB resolution & $640\times480$ \\
Main-matrix demos / regime & 20 \\
Image encoder & ResNet-18 \\
Observation steps & 1 \\
Prediction horizon & 100 \\
Executed steps/query & 100 \\
Policy query period & 5~s \\
Training steps & 100{,}000 \\
Batch size & 8 \\
Learning rate & $1\times10^{-5}$ \\
Temporal ensembling & None \\
\bottomrule
\end{tabular}
\end{table}

\begin{figure*}[!t]
    \centering
    \includegraphics[width=0.8\textwidth]{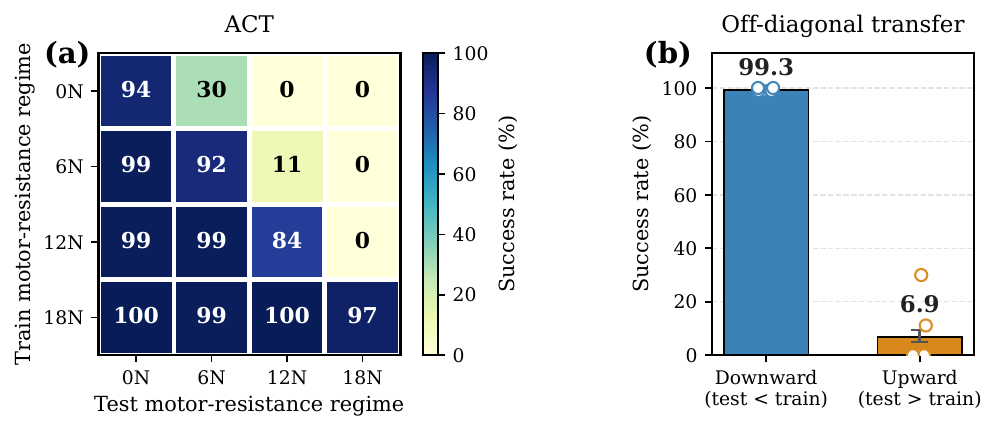}
    \caption{Cross-regime generalization. (a) Rows denote training motor-resistance regimes and columns denote test motor-resistance regimes. Each cell reports success aggregated over three independently trained seeds with 30 trials per seed, for 90 rollouts per train--test entry; values are rounded to the nearest integer. (b) Pooled off-diagonal transfer. Downward transfer denotes test $<$ train and upward transfer denotes test $>$ train. Bars show pooled success rates with 95\% Wilson confidence intervals; open circles denote the six individual off-diagonal train--test entries for each direction.}
    \label{fig:generalization_matrix}
\end{figure*}

\paragraph{Observations and actions}
At each policy query time $t$, the observation is
\begin{equation}
    o_t = \{ I_t^{L}, I_t^{R}, I_t^{G}, q_t, g_t, \tau_t, f_t \},
\end{equation}
where $I_t^{L}, I_t^{R}, I_t^{G}$ are two wrist RGB views and one global RGB view, $q_t \in \mathbb{R}^{12}$ and $g_t \in \mathbb{R}^{2}$ contain both-arm joint and gripper positions, $\tau_t \in \mathbb{R}^{14}$ contains robot-reported joint/gripper torques, and $f_t \in \mathbb{R}^{12}$ contains four calibrated fingertip 3D force readings.
We do not provide force-regime, detachment, task-stage, or device-internal labels. Here ``hidden'' does not mean completely unobservable to the policy: the regime is hidden from vision and is not explicitly labeled, but its interaction consequences may be partially observable through $\tau_t$ and $f_t$. Unless otherwise stated ACT receives all of $o_t$, and actions are 14-D joint and gripper target commands executed at 20~Hz.

\paragraph{Policy architecture and execution}
We evaluate ACT~\cite{zhao2023aloha} as the visuomotor imitation-learning policy throughout the study.
Settings are summarized in Table~\ref{tab:policy_hyperparameters_main}; during evaluation all 100 actions are executed open-loop over 5~s without temporal ensembling or intermediate replanning, after which a new synchronized observation is acquired. A complete episode runs about 40~s, so a 100-step chunk gives roughly eight policy queries per episode and a 50-step chunk about sixteen, though no observation is taken within a chunk.

\paragraph{Training and evaluation protocol}
We collect 20 demonstrations for each programmable regime (0, 6, 12, and 18~N). For the ACT train--test matrix, we train three independently initialized policies per single-regime dataset and evaluate every policy on all four test regimes with 30 trials per seed and cell, yielding 90 rollouts per train--test entry.
For the fixed-budget mixture study, we keep 20 total ACT demonstrations, vary the 6~N/18~N composition, train three seeds per mixture, and evaluate on 6, 12, and 18~N with 30 trials per seed and test regime.
Here, ``fixed budget'' refers to demonstration count; durations are not equalized, and the trajectory-extension control tests whether duration or displacement alone explains the transfer ordering.
For the trajectory-extension control, we additionally collect 20 same-regime demonstrations with deliberately extended post-grasp pulling at 0, 6, and 12~N and evaluate one ACT policy per row with 30 trials per test regime. Every row of Table~\ref{tab:matched_trajectory}, including the non-ext reference rows, is therefore a single-seed 30-rollout evaluation sharing a common seed; the non-ext rows use the same datasets as the corresponding rows of Fig.~\ref{fig:generalization_matrix}, so they differ from its three-seed pooled values by at most one trial in 30. The 0~N and 0~N-ext results are reported in the text of Sec.~\ref{subsec:matched_trajectory}.
For Table~\ref{tab:matched_trajectory}, duration and displacement span gripper closure to the smoothed peak of right-EE height. Pull-direction load is the signed difference of the mirrored right-fingertip local-$y$ channels, baseline-corrected over 0.4~s before pull onset; loaded time runs from onset ($>3$~mm right-EE displacement) to the first post-peak frame below 20\% of peak load, and force impulse integrates positive load. For Fig.~\ref{fig:upward_failure_motion}(d), we plot the same signed local-$y$ difference without pre-onset baseline correction, normalized by close-to-open/termination progress. For clarity, only the shared 18~N test pair is shown, and force traces are not extrapolated.
The real-bottle AP/NP experiment uses 20 demonstrations per pressure condition, trains one ACT policy per condition, and evaluates 30 trials per train--test cell.

\paragraph{Metrics and supporting checks}
A trial succeeds only if the robot removes the stopper, lifts it to the confirmation pose, and places it to finish the episode; the primary metric is success rate.
We report 95\% Wilson intervals for pooled rollout-level proportions where applicable.
We additionally run a single-seed 18~N observation ablation (Table~\ref{tab:modality_ablation_main}) and a 50-step-chunk check (Table~\ref{tab:act_robustness_checks}).
Across all reported policy-evaluation experiments, we execute more than 3,000 real-robot rollouts, excluding demonstration collection. Together with 150 force-profile verification pulls and the 1,000-cycle device robustness test, the study comprises more than 4,000 physical trials and cycles.

\section{Results}
\label{sec:results}
\subsection{Asymmetric Force-Regime Generalization}
\label{subsec:main_matrix}

Figure~\ref{fig:generalization_matrix} shows the cross-regime transfer pattern while the visible task geometry and train--test resistance definitions are fixed. Pooled off-diagonal downward transfer reaches 99.3\%, whereas upward transfer is only 6.9\%, revealing a strong directional asymmetry.

The cell-level pattern follows the pooled result. ACT trained at 18~N transfers nearly perfectly to 0/6/12~N and achieves 97\% in-regime success, while lower-regime policies fail sharply upward. The diagonal entries remain high, so the upward degradation is not a failure to imitate the basic task sequence. The 18~N-trained policy in fact beats each lower-regime policy on that policy's own training regime (100/99/100 vs.\ 94/92/84 at 0/6/12~N), so matching the test regime is not what makes a policy reliable. The diagonal itself is ordered the same way, with 0~N$\rightarrow$0~N the weakest cell at 94\%. Every policy trained at a harder regime scores 99--100\% on the same 0~N test, so the shortfall belongs to the 0~N training set rather than to the 0~N test condition, and Sec.~\ref{subsec:matched_trajectory} shows that simply extending the post-grasp phase of the 0~N demonstrations removes it.

\emph{Seeds.} The ACT result is stable across random initialization: across all 16 train--test cells, the three seeds differ by at most one trial in 30; every zero upward-transfer cell is 0/30 for every seed, and 18~N$\rightarrow$18~N is 29/30 in all three seeds. 

\emph{Chunk length and demonstration subsets.} A natural concern is that the asymmetry is an artifact of executing a long action chunk open-loop. Table~\ref{tab:act_robustness_checks} argues against this: halving the action chunk to 50 steps doubles the replanning rate, from about eight to sixteen queries per episode, but leaves the pattern intact: 12~N$\rightarrow$18~N stays at 0\% while 18~N$\rightarrow$18~N remains high at 93\%. The pull itself is long relative to a chunk: 12~N demonstrations average 7.1~s of post-grasp motion (Table~\ref{tab:matched_trajectory}), spanning one to two chunks at 100 steps and about three at 50 steps. Doubling the updates inside the pull therefore does not recover upward transfer. Demonstration subsampling causes only modest variation without removing the asymmetry, and the hardest upward transfer remains absent in every subset; because the subsets overlap, we treat this as a robustness check rather than a dataset-level variance estimate.

\begin{figure*}[t]
    \centering
    \includegraphics[width=1\textwidth]{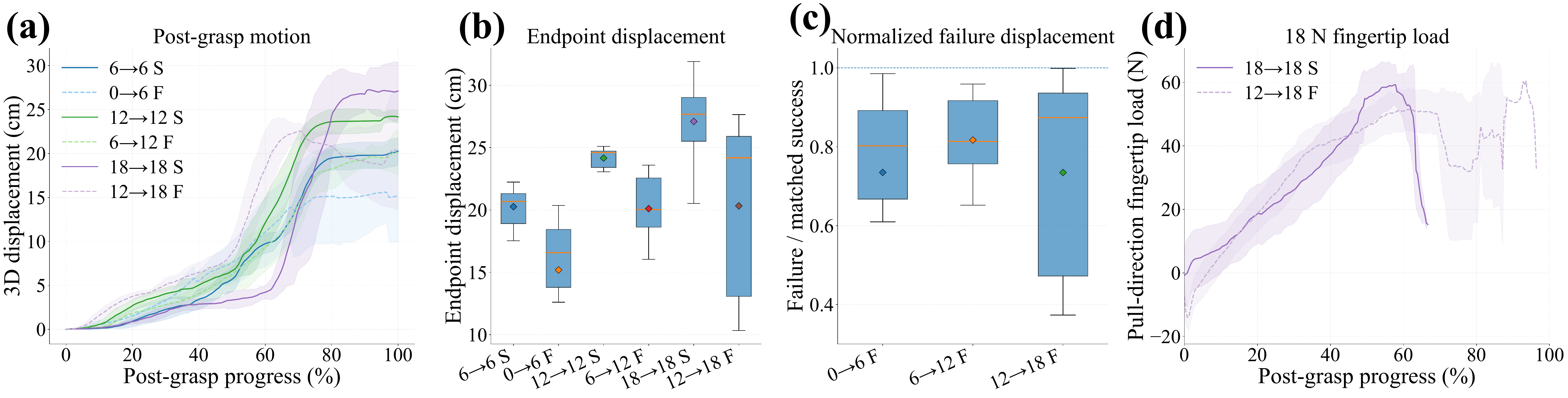}
    \caption{Failure analysis of upward transfer. (a) Right-EE displacement over normalized close-to-open/termination progress; solid curves are successful in-regime executions and dashed curves failed upward transfers (S/F: success/failure). (b) Endpoint post-grasp displacement. (c) Failure-to-matched-success endpoint displacement ratio. (d) Pull-direction fingertip load for the shared 18~N test. For clarity, (d) shows only the hardest-regime pair (18$\rightarrow$18 S vs. 12$\rightarrow$18 F). The quantity in (d) is the uncorrected signed difference of the two mirrored fingertip local-$y$ channels, so it includes the grip preload that both fingertips carry and is a relative internal load, not the external stopper-removal force; its scale is therefore not comparable to the motor-referenced regime labels. Curves in (a,d) show mean $\pm1$ SD; force traces are not extrapolated.}
    \label{fig:upward_failure_motion}
\end{figure*}

\emph{Observation modalities.} In the single-seed 18~N ablation (Table~\ref{tab:modality_ablation_main}), adding torque and fingertip force raises 18~N success from 60\% to 77\% and 97\%, while easier tests remain saturated. Force-related observations therefore matter most exactly where the task is hardest.

Broader high-load behavioral coverage and force-aware observations thus appear together in the successful policies; we do not separate their contributions (Sec.~\ref{sec:discussion}).

Figure~\ref{fig:upward_failure_motion} further characterizes upward-transfer failures. They reach and grasp the stopper but show less post-grasp progression than matched successes. Panel (d) focuses on the shared 18~N test: both policies build substantial pull-direction load, but 18~N-trained successes unload after the main pull, whereas 12~N-trained failures remain loaded later into the episode, i.e.\ they keep pulling on a stopper they never freed.

\begin{table*}[!t]
\centering
\scriptsize
\setlength{\tabcolsep}{3.5pt}
\renewcommand{\arraystretch}{1.03}
\caption{Trajectory-extension control. Each policy uses 20 demonstrations and 30 test rollouts/regime; ``ext'' denotes extended same-regime post-grasp pulling. All rows are single-seed evaluations sharing a common seed: the non-ext rows use the same datasets as Fig.~\ref{fig:generalization_matrix} and differ from its three-seed pooled values by at most one trial in 30. The 0~N and 0~N-ext rows follow the same pattern and are reported in the text. Demonstration statistics are averages over 20 trials; peak force and impulse are normalized to the 6~N set.}
\label{tab:matched_trajectory}
\begin{tabular}{lccc|ccccc}
\toprule
& \multicolumn{3}{c|}{\textbf{Success (\%)}} & \multicolumn{5}{c}{\textbf{Post-grasp demonstration statistics}} \\
\textbf{Training demos} & \textbf{6N} & \textbf{12N} & \textbf{18N} & \textbf{Dur. (s)} & \textbf{Loaded (s)} & \textbf{Disp. (cm)} & \textbf{Peak} & \textbf{Impulse} \\
\midrule
20$\times$6N     & 93  & 13  & 0  & 6.0  & 4.0 & 18.1 & 1.00 & 1.00 \\
20$\times$6N-ext & 100 & 73  & 0  & 8.6  & 4.8 & 32.5 & 0.89 & 1.09 \\
20$\times$12N    & 100 & 87  & 0  & 7.1  & 5.5 & 21.2 & 1.57 & 2.14 \\
20$\times$12N-ext& 100 & 100 & 37 & 10.3 & 6.3 & 35.8 & 1.55 & 2.27 \\
20$\times$18N    & 100 & 100 & 97 & 9.8  & 7.0 & 24.6 & 1.78 & 2.97 \\
\bottomrule
\end{tabular}
\end{table*}

\begin{table}[!t]
\centering
\scriptsize
\setlength{\tabcolsep}{3.6pt}
\renewcommand{\arraystretch}{0.96}
\caption{ACT robustness to chunk length and demonstration subsampling. Entries are success (\%). Main 100-step rows pool three seeds (90/cell); 50-step rows use 30/cell; subset rows pool three overlapping 15-of-20 subsets (30/cell).}
\label{tab:act_robustness_checks}
\begin{tabular}{llcccc}
\toprule
\textbf{Check} & \textbf{Train} & \textbf{0N} & \textbf{6N} & \textbf{12N} & \textbf{18N} \\
\midrule
100-step chunk (main) & 12~N & 99 & 99 & 84 & 0 \\
                       & 18~N & 100 & 99 & 100 & 97 \\
50-step chunk          & 12~N & 100 & 100 & 83 & 0 \\
                       & 18~N & 100 & 100 & 100 & 93 \\
\midrule
15/20 demo subsets     & 12~N & 100 & 100 & 80 & 0 \\
                       & 18~N & 100 & 100 & 100 & 93 \\
\bottomrule
\end{tabular}
\end{table}

\subsection{Longer Post-Grasp Motion Alone Does Not Explain Upward Transfer}
\label{subsec:matched_trajectory}

A natural alternative explanation is that higher-resistance demonstrations transfer downward simply because they contain longer post-grasp trajectories.
Table~\ref{tab:matched_trajectory} tests this by deliberately extending same-regime post-grasp pulling without increasing the programmed resistance.
The ext demonstrations do improve some upward coverage: at the 12~N test, 6~N-ext reaches 73\% against 13\% for plain 6~N training, and at the 18~N test, 12~N-ext reaches 37\% against 0\% for plain 12~N training. The same holds one regime lower, in rows omitted from Table~\ref{tab:matched_trajectory}: 0~N-ext lifts the 6~N test from 30\% to 97\% and the 12~N test from 0\% to 27\%, and it also removes the in-regime deficit of Sec.~\ref{subsec:main_matrix}, taking 0~N$\rightarrow$0~N from 93\% to 100\% under the same single seed. Across all three extended sets, extension buys roughly one regime step of upward coverage and no more: both 0~N-ext and 6~N-ext remain at 0\% on the 18~N test.
The 12~N-ext set is longer and farther than the true 18~N set (10.3 vs. 9.8~s; 35.8 vs. 24.6~cm), yet reaches only 37\% at 18~N compared with 97\% for 18~N training; 6~N-ext reaches 32.5~cm but remains 0\% at 18~N.
Thus, longer motion is not a substitute for harder-regime exposure.
The transfer ordering instead follows sustained loading: time under load and force impulse increase monotonically toward the 18~N set, whereas total duration and displacement do not. What the ext protocol adds is mostly unloaded motion: 6~N-ext adds 2.6~s of duration but only 0.8~s under load, and 12~N-ext adds 3.2~s but again only 0.8~s, so the loaded fraction falls from 67\% to 56\% and from 77\% to 61\%.
The 6~N-ext peak even falls slightly below the 6~N peak (0.89 vs.\ 1.00), because the deliberately extended pull is executed more slowly and smooths the release transient, while its impulse still rises (1.09 vs.\ 1.00): extension adds low-load motion, not load.
Peak force alone is also insufficient, since 12~N-ext and 12~N have nearly identical normalized peaks (1.55 vs. 1.57) but differ in 18~N success (37\% vs. 0\%).
A pull-to-lift check also found lower peak velocity and smaller final displacement on 0/6/12~N than on 18~N in-regime, arguing against unstable over-pulling.

\begin{table}[!t]
\centering
\scriptsize
\setlength{\tabcolsep}{4.6pt}
\renewcommand{\arraystretch}{0.98}
\caption{Observation ablation for 18~N-trained ACT policies. Each entry is success (\%) over 30 rollouts; all rows use the same training seed.}
\label{tab:modality_ablation_main}
\begin{tabular}{lcccc}
\toprule
\textbf{Observation} & \textbf{0N} & \textbf{6N} & \textbf{12N} & \textbf{18N} \\
\midrule
Vision + state & 100 & 100 & 90 & 60 \\
Vision + state + robot torque & 100 & 100 & 90 & 77 \\
Vision + state + robot torque + fingertip force & 100 & 100 & 100 & 97 \\
\bottomrule
\end{tabular}
\end{table}

\begin{figure*}[t]
    \centering
    \includegraphics[width=\linewidth]{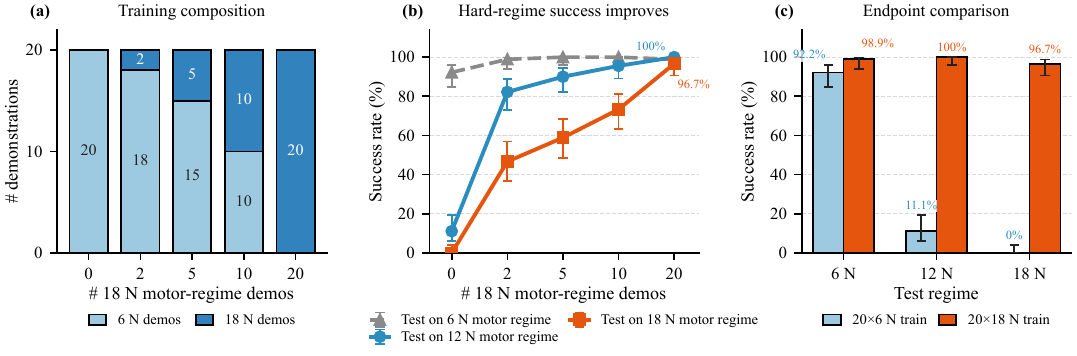}
\caption{Fixed-budget high-resistance demonstration mixtures. (a) Training
compositions use 20 demonstrations, where 6 N and 18 N denote motor-referenced
resistance regimes. (b) Success on 6, 12, and 18 N tests as 18 N demonstrations
are added; each point aggregates 90 rollouts from three seeds with 95\% Wilson
confidence intervals. (c) Endpoint comparison between 20$\times$6 N and
20$\times$18 N training.}
    \label{fig:mixed_demo}
\end{figure*}

\subsection{A Few High-Resistance Demonstrations Expand the Reliable Range}
\label{subsec:mixed_demo}

We test the practical implication of the single-regime results directly, under a fixed demonstration budget. Each ACT policy is trained with 20 demonstrations, but we vary how many come from the 18~N regime: 20$\times$6~N, 18$\times$6~N+2$\times$18~N, 15$\times$6~N+5$\times$18~N, 10$\times$6~N+10$\times$18~N, and 20$\times$18~N.
For each mixture, we train three independently initialized policies and evaluate each policy on 6, 12, and 18~N with 30 trials per test regime, yielding 90 rollouts per plotted condition. The two endpoint conditions reuse the three single-regime 6~N and 18~N policies of Fig.~\ref{fig:generalization_matrix}; only the three intermediate mixtures use newly trained policies.

Figure~\ref{fig:mixed_demo} shows that hard-regime reliability depends strongly on high-resistance coverage, not only demonstration count. The 6~N test remains near-saturated across all mixtures, indicating that adding high-resistance demonstrations does not degrade easier-regime behavior in the tested mixtures. By contrast, 12~N and 18~N success increase rapidly as 18~N demonstrations are added.
With only two 18~N demonstrations in the 20-demo dataset, 12~N success improves from 11.1\% to 82.2\%, and 18~N success improves from 0\% to 46.7\%. With full 18~N training, performance reaches 98.9\% on 6~N, 100\% on 12~N, and 96.7\% on 18~N.
High-resistance demonstrations contain broader coverage of longer contact-maintenance and delayed-release states, which remain usable in easier regimes but are scarce in low-force data. This coverage is associated with successful transfer; as in Sec.~\ref{subsec:main_matrix}, we do not separate its contribution from the policy's use of force-related observations.

\begin{figure*}[t]
    \centering
    \includegraphics[width=0.9\linewidth]{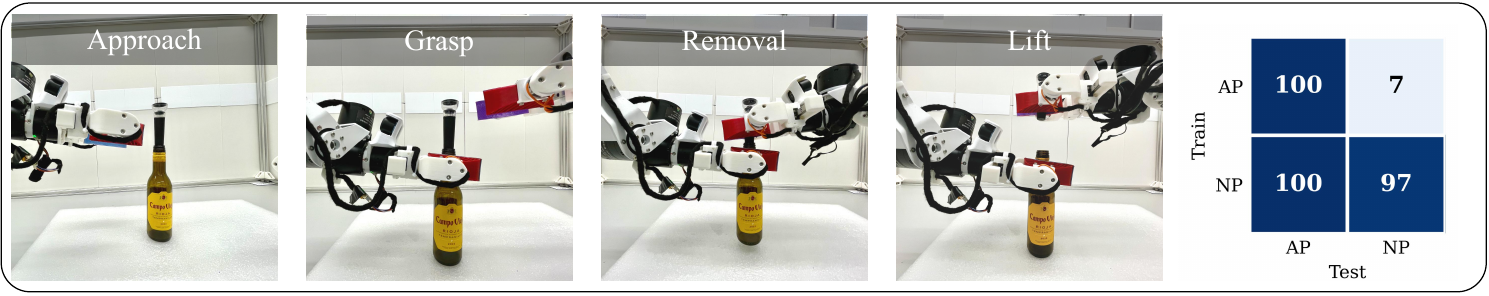}
    \caption{
    Real-bottle AP/NP evidence.
Frames show representative execution stages; the matrix reports train--test success rates (\%), with rows as training conditions and columns as test conditions. Each condition uses a single trained ACT policy evaluated over 30 trials per cell.
NP-trained policy transfers reliably to AP, whereas AP-trained policy rarely succeeds under NP.}
    \label{fig:real_transfer}
\end{figure*}

\subsection{Real-Bottle Evidence under Pressure-Induced Resistance}
\label{subsec:real_transfer}

We further test whether the harder-to-easier transfer trend appears outside the programmable device using a real wine bottle with atmospheric-pressure (AP) and negative-pressure (NP) conditions.
Because pulling force is difficult to control precisely in real bottles, AP/NP provides an easier/harder comparison rather than an exact numerical match to the programmable regimes. For AP, the pumpable stopper is inserted without pumping; for NP, the same stopper is sealed and pumped 70 times before each trial, creating suction-related removal resistance. A handheld digital force gauge verifies that NP requires approximately 22~N peak external removal force, which is of the same order as the 18~N regime plus its 2--3~N passive baseline.

Figure~\ref{fig:real_transfer} reports AP/NP cross-condition testing using the same full-observation ACT configuration as the programmable-device experiments, including vision, robot state, robot-reported torques, and gripper-mounted 3D force sensing. The NP-trained policy transfers reliably to AP, whereas the AP-trained policy rarely succeeds under NP, mirroring the downward-compatibility trend on the programmable platform and suggesting that the asymmetry is not merely a motorized-device artifact.

\begin{figure}[t]
    \centering
    \includegraphics[width=0.32\linewidth]{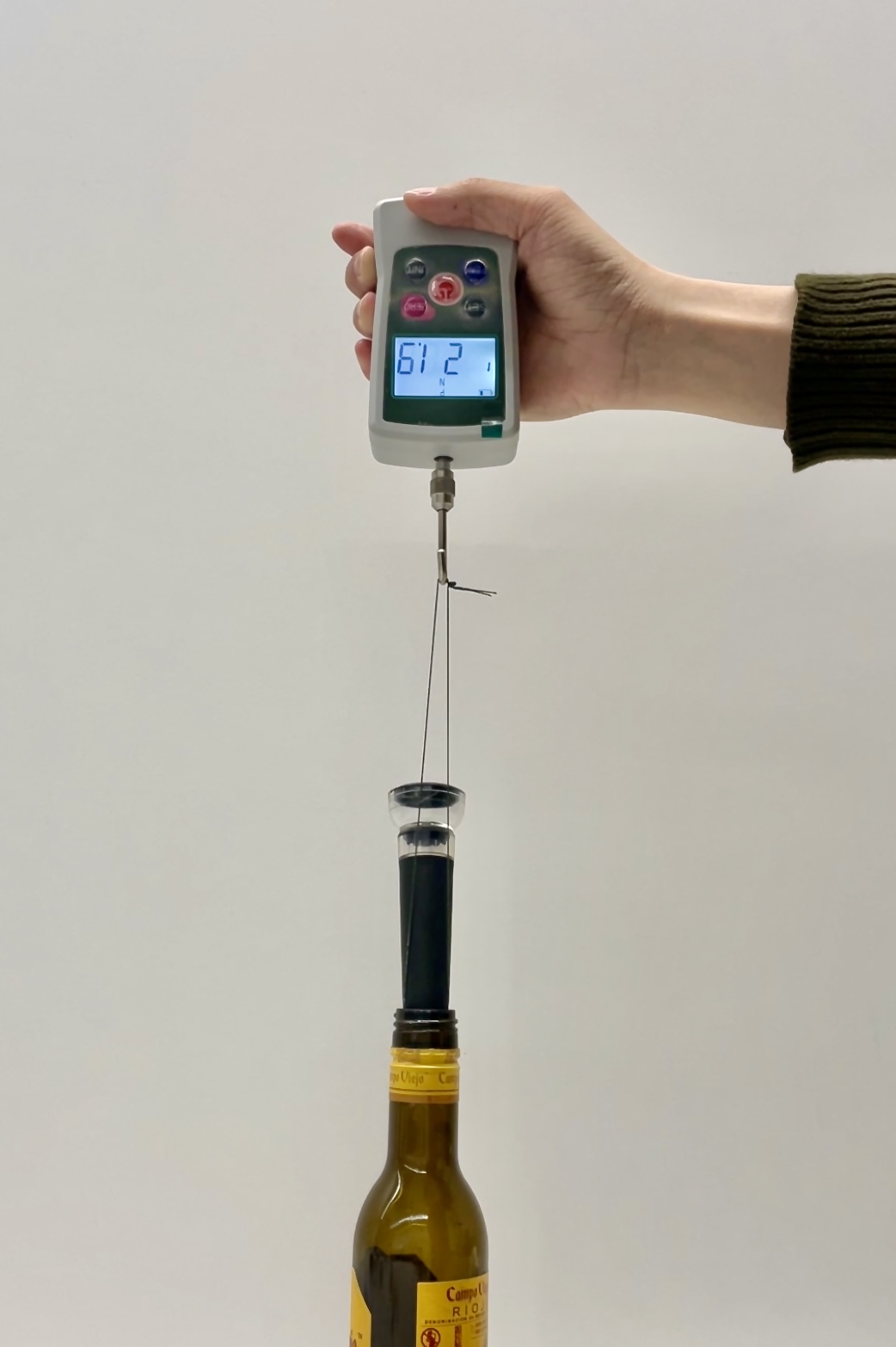}
    \caption{Force verification for the real-bottle NP condition. A pumpable vacuum wine stopper is pumped 70 times and measured with a handheld digital force gauge in peak-hold mode. Across ten measurements, peak removal force is consistently around 22~N.}
    \label{fig:real_bottle_force_gauge}
\end{figure}

\begin{figure*}[t]
    \centering
    \includegraphics[width=0.82\linewidth]{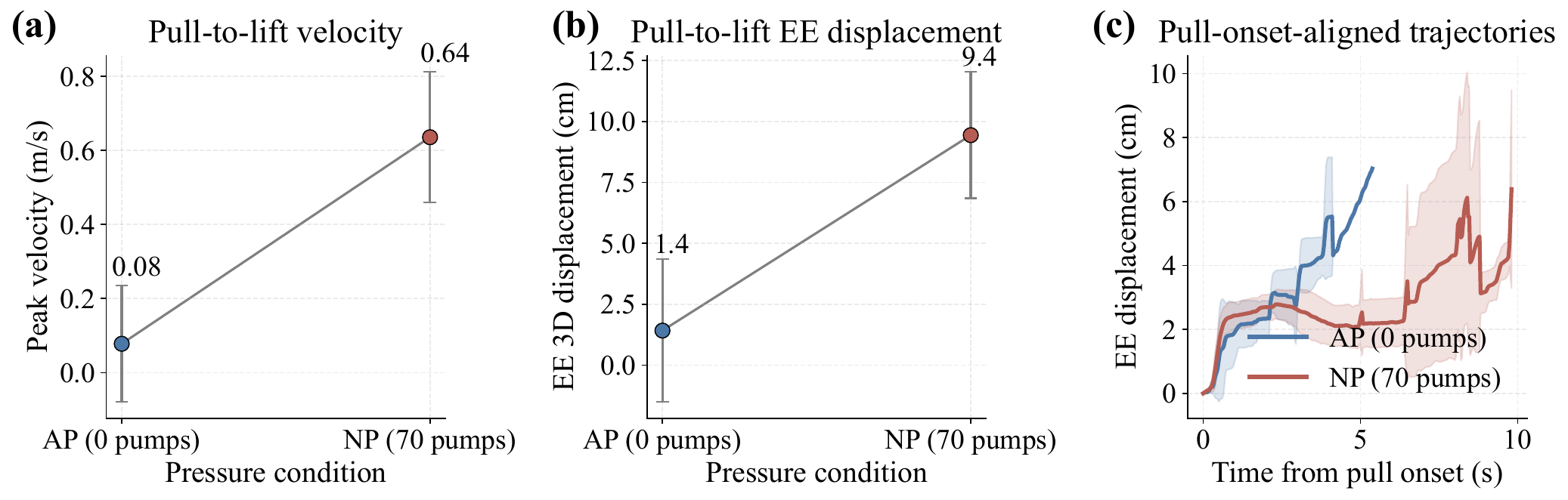}
    \caption{Pull-to-lift motion stability of the NP-trained policy under AP and NP conditions. Statistics are computed over successful rollouts (AP: $n=30$, NP: $n=29$). Points in (a,b) show means with error bars
denoting $\pm1$ SD. Curves in (c) show pointwise means with shaded regions denoting $\pm1$ SD; at each time point, statistics use trajectories with valid data at that time. NP produces larger peak end-effector velocity, larger final 3D displacement, and longer trajectories, as its higher removal resistance would predict.}
    \label{fig:real_bottle_stability}
\end{figure*}

The force-gauge measurement (Fig.~\ref{fig:real_bottle_force_gauge}) verifies NP as harder, while Fig.~\ref{fig:real_bottle_stability} shows that NP-trained transfer to AP uses shorter, less energetic pull-to-lift motion, providing no evidence of unstable over-pulling.

\section{Discussion, Limitations, and Conclusion}
\label{sec:discussion}

\paragraph{Implications}
For extraction-like contact-rich tasks, imitation-dataset design should consider not only visible appearance, task labels, and object instances, but also interaction regimes that change the required contact behavior.
Physical domain randomization is complementary: it varies an axis once identified, whereas our result concerns the directional cost of leaving that axis partly uncovered.
The practical rule this yields for the setting studied here is concrete: when an existing dataset is concentrated in easier regimes, adding a few demonstrations from the hardest expected regime expands the reliable operating range far more than adding easier data or longer easier trajectories, and in our mixtures costs nothing at the easy end.

\paragraph{Limitations}
Our evidence is limited to stopper-removal settings in which harder regimes extend the same successful extraction behavior required in easier regimes, such as sustained contact, longer loaded pulling, and task-appropriate release timing; downward compatibility should therefore not be treated as universal. Tasks requiring qualitatively different strategies, direction-changing contacts, or strict over-force constraints may not show the same ordering.
We also do not factor motor resistance away from the trajectories and contact signals it induces, so ``behavioral coverage'' is a dataset-level description of what harder-regime demonstrations contain, not a claim about an internal representation learned by ACT.
We evaluate one architecture. The study is bounded by physical rollouts rather than by training: 20 demonstrations per regime is the budget at which a 16-cell train--test matrix, a mixture sweep, and a trajectory-extension control are all feasible on one real bimanual platform, and ACT is reliable there, whereas diffusion-based policy classes normally need considerably more data. Matching them would raise the per-condition budget and confound policy class with data quantity. Time under load and force impulse in the demonstrations, the quantities that track transfer in Table~\ref{tab:matched_trajectory}, are properties of the dataset and not of the learner. We therefore hypothesize that a similar dataset-level ordering may appear for other policy classes trained on the same data; the present results do not establish this, and a negative result would localize the effect to ACT's chunked open-loop execution.
A second budget-related caveat runs the other way: our subset check reduces demonstrations and the asymmetry persists, but we do not test whether \emph{increasing} the number of easy-regime demonstrations beyond 20 eventually closes the upward gap. Our fixed-budget mixtures show that composition matters at a fixed count; they do not bound what pure low-force data could achieve at a much larger count.
Pooled Wilson intervals treat the 90 rollouts behind a cell as independent although they come from three seeds; per-seed counts differ by at most one trial in 30 (Sec.~\ref{subsec:main_matrix}), so the clustering barely widens them, but the overlapping subset test is not a variance estimate and dataset-level variability remains unmeasured. Temporal ensembling and per-step closed-loop execution remain untested.
Future work should test broader force, torque, and constraint regimes, and inference-time interventions that mask, delay, or replace force observations to separate behavioral coverage from the policy's use of interaction signals.

\paragraph{Conclusion}
Under controlled hidden pulling resistance, ACT shows that higher-regime training covers easier tests far better than lower-regime training covers harder tests.
Trajectory-extension controls show that trajectory length alone does not explain this asymmetry, while fixed-budget mixtures and real-bottle evidence show its practical relevance.
For extraction-like manipulation, our results motivate treating hidden physical-regime coverage as an explicit data-collection and evaluation axis.

\section*{Acknowledgment}
OpenAI ChatGPT assisted with language and wording in the Abstract, Introduction, Methods, Results, and Discussion. All technical content, experiments, analyses, results, and conclusions were produced and verified by the authors.

\bibliographystyle{IEEEtran}
\bibliography{refs}

\end{document}